\documentclass[10pt,twocolumn,letterpaper]{article}

\usepackage[pagenumbers]{cvpr} 
\usepackage{stfloats}

\definecolor{cvprblue}{rgb}{0.21,0.49,0.74}
\usepackage[pagebackref,breaklinks,colorlinks,allcolors=cvprblue]{hyperref}

\def\confName{CVPR}
\def\confYear{2027}

\title{Seeing Through Hands: Robust 3D Signer Face Reconstruction via Synthetic Occlusions and Visibility-Guided Temporal Attention}

\author{Shreya Kumar \qquad Ronglai Zuo\\
Imperial College London\\
{\tt\small \href{https://shreyak5.github.io/seeing-through-hands/}{https://shreyak5.github.io/seeing-through-hands/}}}

\begin{document}

\twocolumn[{%
\renewcommand\twocolumn[1][]{#1}%
\maketitle
\begin{center}
  \centering
  \captionsetup{type=figure}
  \includegraphics[width=0.9\linewidth]{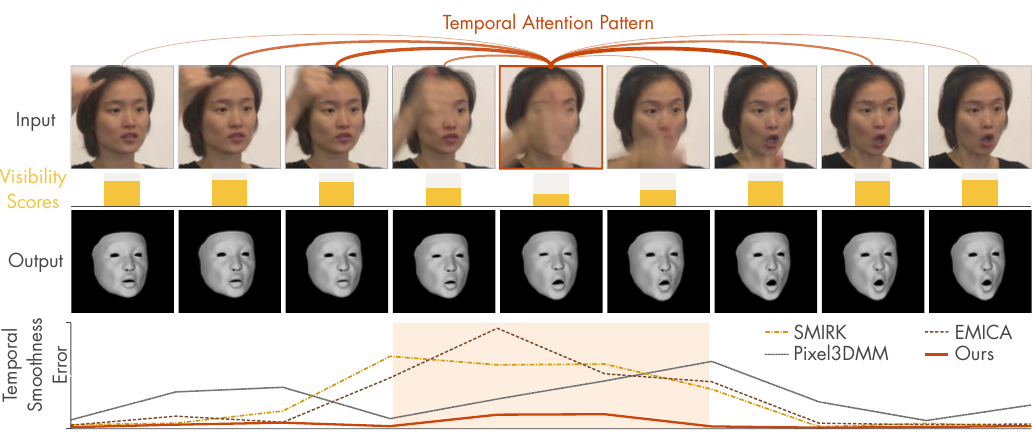}
  \captionof{figure}{\textbf{Our framework robustly reconstructs temporally smooth 3D faces from sign language videos, even under hand occlusions.} Trained with synthetic occlusion data and a visibility-guided temporal transformer, our model recovers plausible facial geometry when a signing hand heavily occludes the face (red-bordered frame). A per-frame visibility score (yellow bars) steers temporal attention towards nearby, highly visible frames (red arcs; thicker indicates stronger attention). The plot of temporal smoothness error between adjacent frames (bottom; lower is better) shows that the error of the baselines~\cite{smirk, emoca, deca, mica, spectre, pixel3dmm} spikes within the occluded frames (shaded region), while ours remains low throughout, quantitatively confirming that our reconstructions stay stable under occlusion.}
  \label{fig:teaser}
\end{center}%
}]

\begin{abstract}
Facial expressions play a vital role in sign language interpretation. Accurately reconstructing a signer’s 3D face from a monocular video is therefore an important task, enabling downstream applications such as sign language generation with expressive 3D signing avatars. However, existing 3D face reconstruction methods fall short in this setting, as they are primarily designed for single images and degrade when hands occlude the face, a frequent occurrence during signing. We introduce a 3D face reconstruction method that plausibly recovers facial geometry under hand-over-face occlusions while producing temporally smooth reconstructions across video sequences. Our novel visibility-guided temporal transformer leverages per-frame visibility scores to govern cross-frame information sharing. In addition, we augment training data with synthetic occlusions to provide direct ground-truth supervision for occluded faces. Across three sign language datasets, our method outperforms state-of-the-art reconstruction baselines in temporal smoothness, particularly under heavy occlusion, while maintaining comparable landmark error and producing visibly more realistic reconstructions. Ultimately, our approach enables accurate 3D annotation of sign language data, advancing the generation of realistic signing avatars with meaningful facial expressions.
Code and models will be publicly available to facilitate future research.

\end{abstract}

\section{Introduction}
\label{sec:intro}

Sign language research plays a vital role in bridging communication barriers for the Deaf and Hard-of-Hearing (DHH) community. Within this domain, core research spans two complementary paradigms: Sign Language Translation (SLT)~\cite{slt1, slt2, slt3,chentwo,zuo2024towards}, which maps a sign language video to its spoken language translation, and Sign Language Generation (SLG)~\cite{slg1, slg2, slg3, slg4, slg5,zuo2026seel,liu2026llm,yu2026focal,qi2026signmod,qiao2026signbot,low2026signspark}, which translates textual inputs into animated sign language sequences. To deliver clear, natural, and expressive outputs, modern SLG frameworks~\cite{soke, neural-sign-actors,zuo2026madis,zuo2024simple,symeonidisherzig2026lacros,liu2026semantic,sung2026context,lee2026signer,symeonidis2026m3t,he2026naturalness,yu2025signavatars,yin-etal-2024-t2s} predominantly adopt 3D signing avatars modelled via 3D Morphable Models (3DMMs) such as SMPL~\cite{smpl} and SMPL-X~\cite{smpl-x}.

To enable end-to-end learning for avatar-based SLG, existing works rely on offline pose extraction pipelines~\cite{osx} to automatically annotate large-scale 2D sign language datasets with 3D human body and hand parameter sequences. These pipelines are engineered to prioritise high-precision tracking of hand signs and full-body postures. However, sign language communication depends on both manual features (hand shapes, trajectories) and non-manual features (facial expressions, mouthings, head tilts, body posture), with non-manual cues bearing crucial grammatical, lexical, and tonal meaning.

Despite their importance, facial expressions are frequently neglected or poorly captured by standard pose extraction pipelines. While a straightforward solution might be to integrate off-the-shelf state-of-the-art (SOTA) monocular 3D face reconstruction methods~\cite{smirk, pixel3dmm}, which excel at modelling fine-grained, highly expressive facial nuances from single 2D images, these methods fall short when applied directly to sign language video datasets for two fundamental reasons:
\begin{itemize}
    \item \textbf{Frame-Independent Processing.} Most top-performing face reconstruction models operate strictly per-frame on single images. Processing video frames independently discards vital temporal context, producing severe temporal jitter and inconsistent facial trajectories over time.
    \item \textbf{Failure Under Occlusion.} Standard 3D face models degrade significantly under severe facial occlusions. In sign language communication, hand-over-face occlusions occur frequently during natural signing, causing frame-independent models to produce distorted or arbitrary facial geometry whenever the face is partially hidden.
\end{itemize}

Plausible geometry recovery for occluded facial features therefore requires temporal context from neighbouring frames. Recovering the hidden face may seem unnecessary, since the hand covers it in the full-body 3D model anyway. However, these 3D annotations serve as ground-truth supervision for SLG models trained alongside text. Such models ingest full SMPL-X sequences, occluded frames included. Corrupt facial parameters in these frames inject noise into the training signal and hinder the alignment between text and non-manual expressions. As non-manual features alter sentence meaning, this directly degrades the clarity of generated signing avatars.

To address these challenges, we introduce a temporal 3D face reconstruction framework tailored for sign language video annotation. Specifically, we incorporate synthetic hand-over-face occlusion supervision so the model learns an explicit understanding of facial geometry under severe occlusions. To leverage this supervision effectively, our architecture integrates a visibility-guided temporal transformer that supplies the multi-frame context ignored by frame-independent methods. Using per-frame visibility scores, this transformer biases the attention pattern so each frame selectively attends to visible neighbouring frames beyond immediate neighbours, avoiding noise from occluded regions while using local windowed attention to prevent quadratic ($O(N^2)$) computational growth. In summary, our main contributions are as follows:
\begin{itemize}
    \item \textbf{Synthetic Hand Occlusions.} We introduce a novel pipeline for generating synthetic hand-over-face occlusions on sign language datasets, providing explicit ground-truth supervision of occluded facial geometry.
    \item \textbf{Visibility-Guided Temporal Transformer.} We propose an end-to-end spatio-temporal architecture featuring a local windowed temporal transformer biased by per-frame visibility scores to aggregate context from clean neighbouring frames.
    \item \textbf{Comprehensive Evaluation.} We demonstrate significant improvements in temporal smoothness and visual reconstruction under occlusion compared to SOTA baselines, while maintaining competitive landmark accuracy.
\end{itemize}

\section{Related Work}
\label{sec:related-work}

\begin{figure*}[t]
  \centering
   \includegraphics[width=\linewidth]{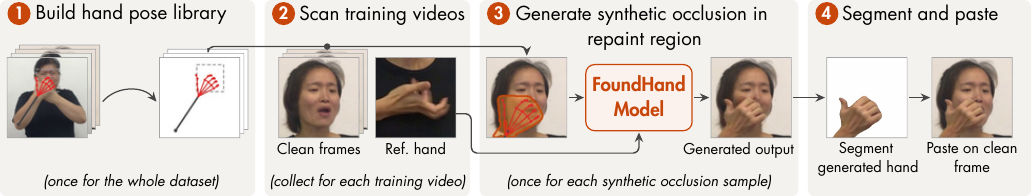}

  \caption{\textbf{Overview of our synthetic occlusion generation pipeline.} (1) A hand pose library is built once per dataset from genuine occlusion events detected with DWPose~\cite{dwpose}. (2) Each training video is scanned to collect clean, unoccluded frames and a reference hand. (3) A randomly sampled pose from the library defines a repaint region on a clean frame. Conditioned on this pose and the reference hand, FoundHand~\cite{foundhand} synthesises a realistic hand and forearm within the region. (4) The synthesised hand is segmented with SAM2~\cite{sam2} and pasted onto the original clean frame.}
    \label{fig:synthetic-occlusion-pipeline}
\end{figure*}

\noindent\textbf{3D Sign Language Data.}
Large-scale sign language datasets~\cite{how2sign, csl-daily, phoenix-2014t, openasl, bsl-1k,niu2023hksl} are primarily available as 2D RGB videos paired with spoken language translations. They do not include ground-truth 3D annotations of the signer. However, such annotations are important for several downstream applications, most notably avatar-based sign language generation (SLG). Several works~\cite{soke, neural-sign-actors, sgnify, dexavatar, signavatar,ma2026ordihand} therefore annotate 2D signing videos automatically with sequences of 3D parameters. They typically use parametric human body models such as SMPL~\cite{smpl} or SMPL-X~\cite{smpl-x} as the output representation, as these offer a strong balance between expressivity and computational efficiency. To capture holistic signing motion, SMPL-X integrates full-body parameters with the FLAME head model~\cite{flame} for facial expressions and the MANO hand model~\cite{mano} for hand shapes. Common annotation pipelines combine baseline estimators such as OSX~\cite{osx} with MediaPipe~\cite{mediapipe} landmarks, and SOKE~\cite{soke} further integrates WiLoR~\cite{wilor} for precise hand pose extraction. However, these pipelines prioritise manual features, namely body and hand trajectories. As a result, they consistently fail to recover fine-grained non-manual features, such as facial expressions and mouthings.

\noindent\textbf{Monocular 3D Face Reconstruction.}
Existing literature explores monocular 3D face reconstruction from 2D images~\cite{deca, emoca, spectre, mica, pixel3dmm, smirk, tokenface, flowface}, utilising 3D Morphable Models (3DMMs) such as FLAME~\cite{flame} to constrain the solution space to plausible human faces. These methods generally fall into two categories: optimisation-based and regression-based approaches. Optimisation-based methods~\cite{pixel3dmm, flowface, pix2nphm} iteratively update parameters to minimise photometric and geometric loss functions per image, yielding high per-image accuracy but remaining computationally prohibitive for large-scale video annotation. In contrast, regression-based methods~\cite{deca, mica, emoca, spectre, smirk, tokenface} train deep neural networks to directly regress 3DMM parameters in a single forward pass, offering high computational efficiency, which makes them ideal for processing large sign language video collections. Most of these monocular face reconstruction models are trained with self-supervision via an analysis-by-synthesis framework, minimising geometric, photometric, and perceptual losses between rendered predictions and input images.

\noindent\textbf{Occlusion Synthesis and Reconstruction.}
ViDiHand~\cite{vidihand} achieves strong 3D hand reconstruction under heavy occlusion by leveraging the priors of a pretrained video diffusion model, but relies on supervision from hand datasets with ground-truth 3D annotations. No equivalent annotations exist for facial geometry beneath hand-over-face occlusions in sign language datasets. Prior works synthesise occlusions by compositing hands onto face images, but only for 2D tasks such as gesture recognition~\cite{hand2face} and occlusion segmentation~\cite{natocc}. In contrast, we synthesise realistic hand-over-face occlusions with a hand-specialised diffusion model~\cite{foundhand}, providing explicit ground-truth supervision for 3D face reconstruction. Concurrently, KEEPSIGN~\cite{isotton2026keepsign} also trains on synthetic hand-over-face occlusions in sign language video, but pastes segmented real hand crops whose pose is fixed by the source frame.
Our diffusion-based synthesis instead renders any sampled signing pose in the signer's own hand appearance. KEEPSIGN uses per-frame lip and eye occlusion scores to gate how strongly a temporal module corrects each frame, whereas our visibility scores reweight temporal attention so that each frame draws context mainly from visible neighbours.

\section{Methodology}
\label{sec:methodology}

\Cref{fig:teaser} illustrates our task of reconstructing 3D faces from sign language videos, where the signing hand frequently occludes the face. Given a monocular video, we regress per-frame FLAME~\cite{flame} parameters that are accurate when the face is visible, plausible when it is hidden, and temporally smooth. Our framework has two complementary components. First, a synthetic hand-over-face occlusion generation pipeline (\Cref{sec:synthetic-occlusion-generation}) leverages an image-to-image diffusion model to augment training data with explicit ground-truth supervision under occlusion. Second, a spatio-temporal architecture (\Cref{sec:overall_architecture}) centres on a visibility-guided temporal transformer that aggregates surrounding temporal context to plausibly recover facial geometry in occluded regions.

\subsection{Synthesising Occlusion Data}
\label{sec:synthetic-occlusion-generation}

Large-scale sign language datasets lack ground-truth facial geometry beneath hand-over-face occlusions, which makes it difficult to train a model to recover hidden facial features. We therefore introduce a synthetic occlusion generation pipeline that renders realistic hand occlusions onto clean video frames. We augment the training data with these frames and use the unoccluded originals as reconstruction targets. \Cref{fig:synthetic-occlusion-pipeline} illustrates the four steps of the pipeline.

\noindent\textbf{Step 1: Building the Hand Pose Library.}
To ensure our synthetic occlusions look natural and mirror real signing patterns, we construct a dedicated pose library for each dataset from genuine hand-over-face frames. Specifically, we use DWPose~\cite{dwpose} keypoints to define a tight, unpadded face bounding box and a corresponding hand bounding box from confident hand detections. Frames are selected as valid occlusion events when the hand box overlaps $20\%$ to $60\%$ of the face box area; the $60\%$ upper bound filters out severe occlusions where face detection and landmark estimates become unreliable. To guarantee high pose quality, we require confident detections for the wrist, middle knuckle and elbow, and for at least $70\%$ of the hand joints. For each valid sample, we store the 21 hand keypoints and the corresponding elbow keypoint relative to the face box centre and scale them by its longer side. This relative coordinate representation allows poses to be seamlessly transferred to any signer's face at the correct position and scale.  This process yields a diverse library of at least $6.8\text{k}$ occlusion hand poses per dataset.

\noindent\textbf{Step 2: Scanning Training Videos.}
Using the DWPose~\cite{dwpose} hand and face bounding boxes defined in Step 1, we scan each training video to collect clean frames and reference hands. Frames with zero overlap between the hand and face boxes are retained as candidate clean frames to serve as the base for synthetic occlusion generation. From these clean frames, we extract up to two sharp, high-confidence reference hands per video (one left and one right) to guide the appearance of the generated hand.

\noindent\textbf{Step 3: Generating Hand-over-Face Occlusions.}
To synthesise an occlusion, we randomly sample a target pose from our pose library and pair it with a clean base frame. We employ FoundHand~\cite{foundhand}, an image-to-image diffusion model trained to synthesise realistic hands, and condition it on the following inputs:
\begin{itemize}
    \item \textbf{Clean Face Crop:} A crop of the clean base frame centred on the signer's face.
    \item \textbf{Target Pose Keypoints:} The 21 hand keypoints of the sampled pose, scaled and positioned relative to the face.
    \item \textbf{Repaint Region Mask:} A binary mask that defines which pixels of the clean face crop the model may change. It covers the convex hull of the target pose hand keypoints, giving the new hand space to be drawn. We also include a strip from the wrist to the elbow keypoint in the repaint region, mimicking a forearm. This allows a connected forearm to be generated and avoids unrealistic floating hands. During generation, latents outside the mask are reset to those of the clean input at every denoising step, so only the masked region changes.
    \item \textbf{Reference Hand Crop:} A crop of a reference hand from the same video, with its 21 keypoints and SAM2~\cite{sam2} mask. The reference ensures the generated hand matches signer-specific attributes such as skin tone.
\end{itemize}

\noindent\textbf{Step 4: Segmenting and Pasting.}
We segment the synthesised hand from the Step 3 output using SAM2~\cite{sam2} and paste only this onto the original clean frame, with a slight Gaussian blur along the mask boundary. This is necessary because the VAE decoding in FoundHand~\cite{foundhand} adds subtle noise across the image, and non-hand pixels in the repaint region can drift from the original. Pasting only the hand leaves every unoccluded pixel of the clean frame untouched.

\begin{figure}[t]
  \centering
   \includegraphics[width=0.9\linewidth]{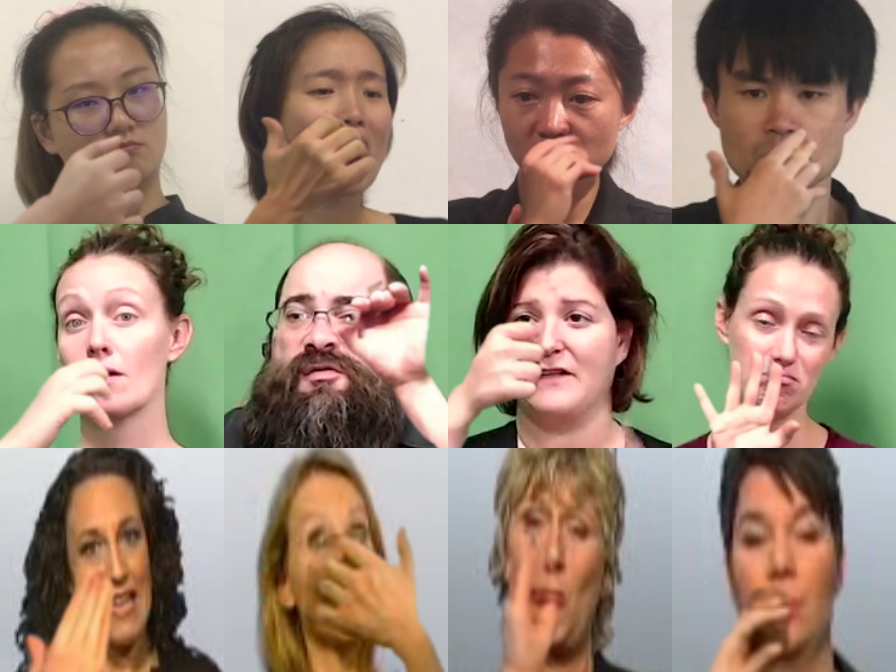}
   \caption{\textbf{Hand-over-face occlusions generated by our synthetic occlusion pipeline.} Rows show samples from CSL-Daily~\cite{csl-daily} (top), How2Sign~\cite{how2sign} (middle) and PHOENIX-2014T~\cite{phoenix-2014t} (bottom). The synthesised hands cover a range of hand poses and match each signer's skin tone.}
   \label{fig:synthetic-occlusions-samples}
\end{figure}

To prevent unnatural temporal transitions during training, we ensure that $1\text{--}2$ synthetic occlusions are generated per training window of 32 frames, spaced at least 4 frames apart. We generated a total of $298{,}214$ synthetic occlusions across $279{,}622$ training windows. As seen in \Cref{fig:synthetic-occlusions-samples}, these synthetic samples achieve high visual realism.

\subsection{Overall Model Architecture}
\label{sec:overall_architecture}

\textbf{Architectural Overview. }
Our architecture builds on SMIRK~\cite{smirk} and TokenFace~\cite{tokenface} while addressing their limitations for sign language video. It comprises four modules: a Vision Transformer (ViT)~\cite{vit} spatial encoder, a visibility-guided temporal transformer, component-specific regression heads and a UNet-style neural renderer. Following TokenFace's factorised encoder design, spatial and temporal processing are kept separate~\cite{vivit}. Image data can therefore train the spatial encoder, while video data trains the full architecture end to end. This exposes the model to a far wider range of identities and in-the-wild settings than video datasets alone. Unlike prior methods~\cite{emoca,deca,spectre} that rely on a classical differentiable renderer, we follow SMIRK and use a neural renderer for self-supervised training. It takes appearance from a sparsely masked input image, so the model need not predict albedo or lighting and can focus solely on geometry.

\begin{figure}[t]
  \centering
  \includegraphics[width=\linewidth]{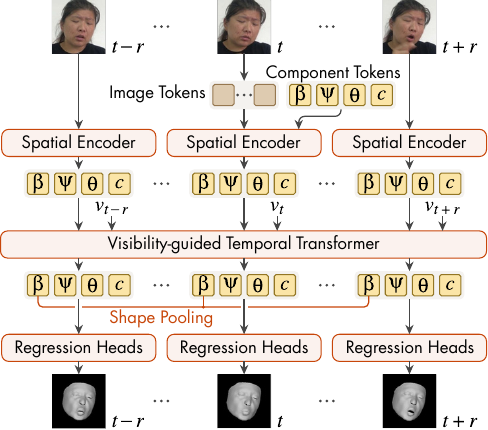}
 \caption{\textbf{Overview of our model architecture.} Each video frame is divided into image patches and encoded independently by the spatial encoder, together with learned component tokens for shape ($\beta$), expression ($\psi$), pose ($\theta$) and camera ($c$). The temporal transformer then refines the component tokens of each frame by attending to neighbouring frames within a radius $r$, guided by per-frame visibility scores $v_t$. Finally, the shape tokens are pooled across the clip to give a consistent face shape, and the regression heads map each frame's tokens to FLAME~\cite{flame} parameters to produce the final 3D face meshes.}
   
   \label{fig:overall-architecture}
\end{figure}

\noindent\textbf{Inference Flow. }
\Cref{fig:overall-architecture} illustrates how our model processes a video at inference time. The neural renderer only provides self-supervision during training and is discarded at test time. Following TokenFace~\cite{tokenface}, the ViT spatial encoder first processes each frame independently. Image patches are encoded alongside four learnable component tokens for shape ($\beta$), expression ($\psi$), pose ($\theta$) and camera ($c$), which attend to the patches and to one another. The patch tokens are then discarded, and the temporal transformer (\Cref{sec:temporal_modelling}) refines the component tokens across neighbouring frames. Since the signer's identity does not change within a video, the shape tokens are pooled across the clip to give a single, consistent face shape. Finally, each component token is mapped to its parameters by a dedicated linear regression head. These predict 300 FLAME~\cite{flame} shape coefficients ($\beta$), 52 expression parameters ($\psi$) including two for eyelid closure~\cite{smirk}, 3 jaw pose parameters ($\theta$) and 6 camera parameters ($c$).

\subsection{Visibility-Guided Temporal Modelling}
\label{sec:temporal_modelling}

As described in \Cref{sec:overall_architecture}, the temporal transformer takes the component tokens produced by the spatial encoder and refines them with temporal context. It is lightweight, with three layers and eight attention heads per layer. Each component token attends to all tokens, of both its own type and the other types, within a local centred window of radius $r$. This local attention avoids the quadratic cost of dense full attention over the whole video. TokenFace~\cite{tokenface} uses a similar design but attends only to immediately adjacent frames ($r = 1$). This improves temporal smoothness but cannot recover the face when an occlusion spans several frames. We therefore set $r = 7$ frames, matching the typical duration of signing occlusions. A wider window would burden the transformer with less relevant context, while a narrower one could not bridge longer occlusions. 

\begin{figure}[t]
  \centering
  \includegraphics[width=0.6\linewidth]{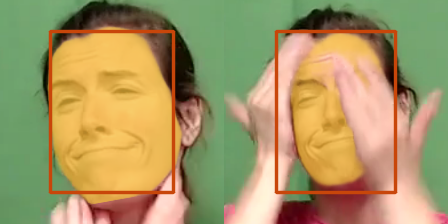}
  \caption{\textbf{Visibility score computation.}
  The red box is the face bounding box detected by RetinaFace~\cite{retinaface}, and the yellow mask is the visible face region segmented by XSeg~\cite{xseg}.
  The visibility score is the ratio of the mask area to the bounding box area.
  The unoccluded frame (left) has a visibility score of 0.934, while the hand-over-face occlusion (right) reduces the score to 0.387.}
  \label{fig:visibility-score}
\end{figure}

\noindent\textbf{Visibility Score.}
A key challenge in temporal refinement is preventing unreliable predictions of heavily occluded frames from corrupting clean neighbouring frames.
We therefore compute a per-frame visibility score, defined as the ratio of the visible face area segmented by XSeg~\cite{xseg} to the area of the face bounding box detected by RetinaFace~\cite{retinaface}. As illustrated in \Cref{fig:visibility-score}, even a fully visible face never reaches a perfect visibility score of 1, since the face mask never fills the bounding box. However, our method uses it only as a relative score which reliably separates occluded frames from their unoccluded neighbours.

\noindent\textbf{Visibility-Guided Attention. }
Within a temporal window of $r$ frames on either side of the query frame, we compute standard softmax attention weights $a_{ij}$ from query token $i$ to key token $j$.
Before the softmax, an ALiBi (Attention with Linear Biases)~\cite{alibi} penalty lowers the attention logits in proportion to the distance between frames.
This prioritises immediate neighbours.
We then scale each weight by the visibility score $v_j$ of the frame containing key $j$ and renormalise to obtain the final attention weight $A_{ij}$:
\begin{equation}
    A_{ij} = \frac{a_{ij} \, v_{j}^{\gamma}}{\sum_{k} a_{ik} \, v_{k}^{\gamma}},
    \label{eq:vis_attention}
\end{equation}
where $\gamma$ controls how strongly low-visibility frames are suppressed.
Attention is therefore controlled by both temporal distance and visibility, so the model discounts occluded frames and relies on nearby clean frames to reconstruct plausible geometry under hand occlusions.

\begin{table*}[t]
  \caption{\textbf{Comparison with state-of-the-art 3D face reconstruction methods on the test splits of three sign language datasets~\cite{how2sign, csl-daily, phoenix-2014t}.}
Landmark error (LE) is measured in pixels on 224$\times$224 images, using landmarks detected by MediaPipe (MP)~\cite{mediapipe} and FAN~\cite{fan} as pseudo ground truth.
Temporal smoothness error (TSE) is measured in millimetres, both over all frames (All) and over occluded frames only (Occ.).
We also report two variants of our method: Ours (spatial only), which omits the temporal transformer, and Ours (w/o synthetic occl.), which is trained without synthetic occlusions.
For all metrics, lower is better, and the best result in each column is in \textbf{bold}.}
  \label{tab:quantitative-metrics}
  \centering
  \setlength{\tabcolsep}{4pt}
  \resizebox{\textwidth}{!}{%
  \begin{tabular}{@{}l|cccc|cccc|cccc@{}}
    \toprule
     & \multicolumn{4}{c|}{How2Sign} & \multicolumn{4}{c|}{CSL-Daily} & \multicolumn{4}{c}{PHOENIX-2014T} \\
    Method & \multicolumn{2}{c}{LE$\downarrow$} & \multicolumn{2}{c|}{TSE$\downarrow$}
           & \multicolumn{2}{c}{LE$\downarrow$} & \multicolumn{2}{c|}{TSE$\downarrow$}
           & \multicolumn{2}{c}{LE$\downarrow$} & \multicolumn{2}{c}{TSE$\downarrow$} \\
    \cmidrule(lr){2-3} \cmidrule(lr){4-5} \cmidrule(lr){6-7} \cmidrule(lr){8-9} \cmidrule(lr){10-11} \cmidrule(l){12-13}
     & MP & FAN & All & Occ. & MP & FAN & All & Occ. & MP & FAN & All & Occ. \\
    \midrule
    SMIRK~\cite{smirk}     & 2.000 & 3.286 & 2.760 & 11.621 & 2.222 & 3.325 & 3.224 & 10.632 & 3.544 & 5.035 & 5.408 & 8.578 \\
    EMICA~\cite{emoca, deca, mica, spectre}     & 2.288 & 3.450 & 2.905 & 11.233 & 2.351 & 3.284 & 3.402 & 10.281 & 4.239 & 5.052 & 6.756 & 10.353 \\
    Pixel3DMM~\cite{pixel3dmm} & 2.231 & 3.300 & 7.240 & 21.051 & 2.514 & 3.597 & 7.027 & 18.114 & 3.376 & 4.294 & 11.700 & 18.395 \\
    \midrule
    Ours         & \textbf{1.736} & 2.927 & \textbf{1.811} & \textbf{4.222} & 1.995 & 3.138 & \textbf{1.909} & \textbf{3.578} & \textbf{2.703} & \textbf{3.972} & 3.345 & \textbf{4.469} \\
    
    Ours (spatial only) & 1.982 & \textbf{2.868} & 2.516 & 7.451 & \textbf{1.969} & \textbf{2.946} & 2.717 & 6.338 & 2.814 & 4.081 & 4.964 & 7.191 \\
    
    Ours (w/o synthetic occl.)       & 1.812 & 3.036 & 1.860 &  4.588 & 2.064 & 3.144 & 1.988 & 3.964 & 2.737 & 4.127 & \textbf{3.302} & 4.496 \\
    \bottomrule
  \end{tabular}%
  }
\end{table*}

\subsection{Training Strategy}
\label{sec:training_strategy}

We train our framework in two stages using a mix of image and video data. The first stage trains the spatial encoder on images and individual video frames. The second stage freezes it and trains the temporal transformer on sign language video clips containing synthetic occlusions.

\noindent\textbf{Spatial Encoder Backbone Training.}
This stage follows SMIRK~\cite{smirk}, extended with 3D supervision from TokenFace~\cite{tokenface}. Without the temporal transformer, we train the spatial encoder, regression heads and UNet-style neural renderer on images and independently sampled video frames. The objective is
\begin{equation}
\begin{split}
\mathcal{L}_{\text{rec}} = {} & \lambda_{\text{lmk}}\mathcal{L}_{\text{lmk}} + \lambda_{\text{MICA}}\mathcal{L}_{\text{MICA}} + \lambda_{\text{pho}}\mathcal{L}_{\text{pho}} \\
& + \lambda_{\text{vgg}}\mathcal{L}_{\text{vgg}} + \lambda_{\text{emo}}\mathcal{L}_{\text{emo}} + \lambda_{\text{mesh}}\mathcal{L}_{\text{mesh}} \\
& + \lambda_{\text{swap}}\mathcal{L}_{\text{swap}} + \lambda_{\text{reg}}\mathcal{L}_{\text{reg}}.
\end{split}
\end{equation}
On data without 3D ground truth, $\mathcal{L}_{\text{lmk}}$ is a 2D landmark loss on FAN~\cite{fan} and MediaPipe~\cite{mediapipe} landmarks, with eye and lip closure terms~\cite{deca,emoca}, gated by the XSeg~\cite{xseg} visible face mask. $\mathcal{L}_{\text{MICA}}$ aligns the predicted shape with MICA~\cite{mica}. $\mathcal{L}_{\text{pho}}$ and $\mathcal{L}_{\text{vgg}}$ are photometric and VGG~\cite{vgg} perceptual losses between the input and rendered images, and $\mathcal{L}_{\text{emo}}$ is the perceptual emotion loss of EMOCA~\cite{emoca}. On data with ground-truth meshes, $\mathcal{L}_{\text{mesh}}$ is a region-weighted vertex loss, and $\mathcal{L}_{\text{swap}}$ enforces consistency when swapping shape parameters between two images of the same identity~\cite{tokenface}. $\mathcal{L}_{\text{reg}}$ regularises the output FLAME~\cite{flame} parameters. We also use the augmented expression cycle of SMIRK to improve expression coverage, with the encoder and renderer updated in alternate steps.

\noindent\textbf{Temporal Transformer Training.}
In this stage, we freeze the spatial encoder, regression heads and neural renderer, and train only the temporal transformer on sign language video clips. The objective is
\begin{equation}
\mathcal{L}_{\text{temp}} = \mathcal{L}_{\text{rec}} + \lambda_{\text{param}}\mathcal{L}_{\text{param}} + \lambda_{\text{msm}}\mathcal{L}_{\text{msm}},
\end{equation}
where $\mathcal{L}_{\text{param}}$ and $\mathcal{L}_{\text{msm}}$ are L2 smoothness losses between adjacent frames. $\mathcal{L}_{\text{param}}$ acts on the expression, pose and camera parameters. Shape is excluded, as it is pooled over the clip. $\mathcal{L}_{\text{msm}}$ acts on the mesh vertices, using the region weights of $\mathcal{L}_{\text{mesh}}$.
Both losses are upweighted when the visibility scores of adjacent frames differ by more than a threshold, penalising temporal jitter at occlusion transitions. Training clips include the synthetic occlusions (\Cref{sec:synthetic-occlusion-generation}), which provide ground-truth supervision for the occluded face.

\section{Experiments}
\label{sec:experiments}

\begin{figure*}[t]
  \centering
  \includegraphics[width=\linewidth]{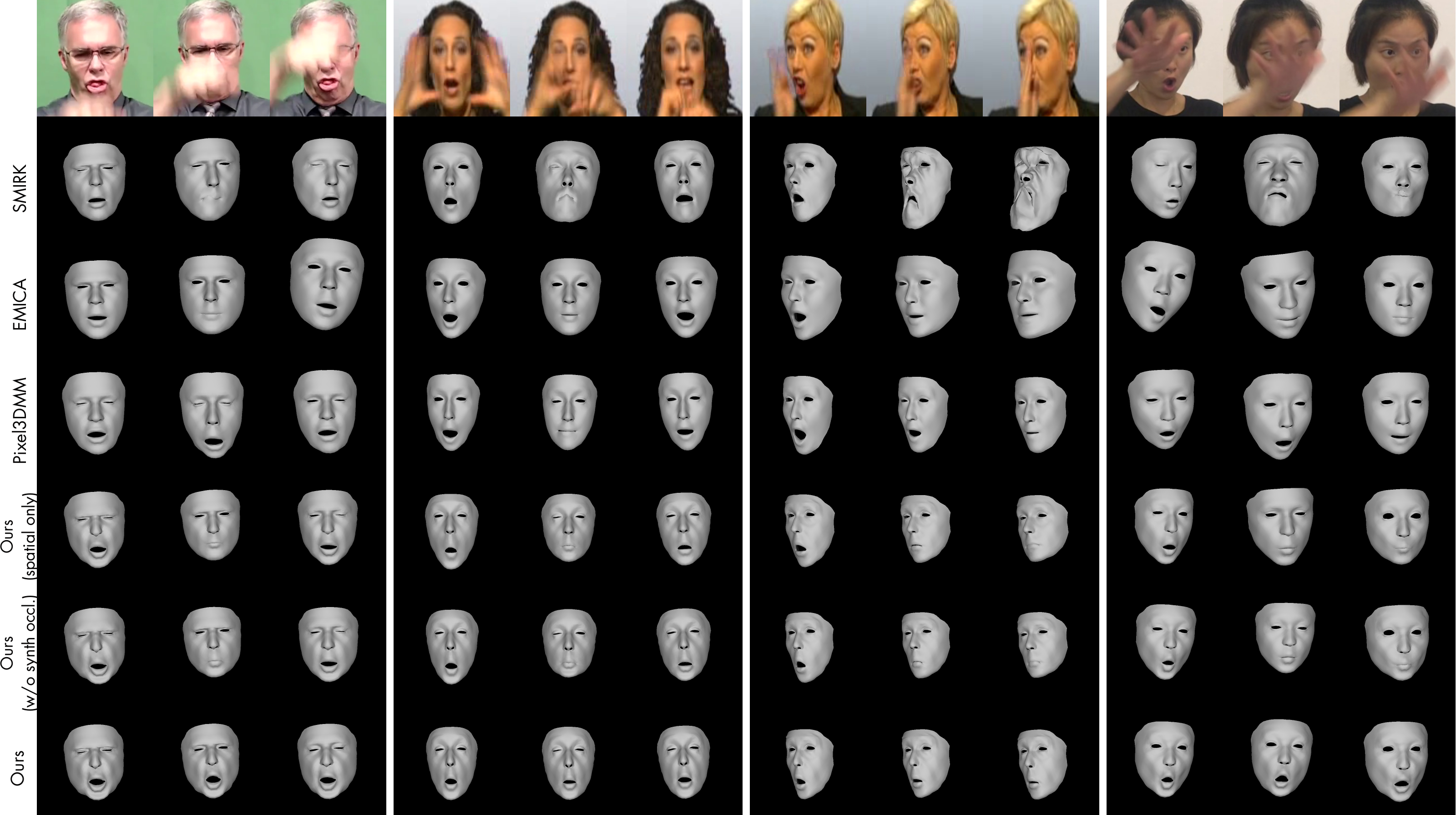}
 \caption{\textbf{Qualitative comparison of 3D face reconstruction under hand-over-face occlusion.}
Each block shows three frames from one sign language sequence. From top to bottom, the rows show the input frames, followed by the reconstructions from SMIRK~\cite{smirk}, EMICA~\cite{emoca, deca, mica, spectre} and Pixel3DMM~\cite{pixel3dmm}. The last three rows show variants of our model: the spatial encoder only (spatial only), our model trained without synthetic occlusions (w/o synthetic occl.) and the complete model (Ours).}
   \label{fig:occlusion_handling_sequences}
\end{figure*}

\noindent\textbf{Datasets.} 
We train on a mixture of sign language and general face data, comprising both images and videos. The sign language data consists of CSL-Daily~\cite{csl-daily}, PHOENIX-2014T~\cite{phoenix-2014t} and How2Sign~\cite{how2sign}. The face data falls into two groups: datasets with ground-truth 3D meshes available~\cite{famos, headspace, dad3heads, coma, vocaset} and datasets without~\cite{CelebA, FFHQ, BUPT-CBFace, mead, afew1, afew2}. For preprocessing, we detect face bounding boxes in all input frames using RetinaFace~\cite{retinaface}. Each box is padded and resized to $224 \times 224$ pixels.

\noindent\textbf{Implementation Details.}
Training proceeds in two stages, with 30k steps for the spatial encoder, followed by 20k steps for the temporal transformer. We use an initial learning rate of $1 \times 10^{-5}$ with a linear warm-up over 1,000 steps. For the visibility-guided transformer, we empirically set $\gamma = 3$. Following TokenFace~\cite{tokenface}, the spatial encoder is initialised with FaRL~\cite{farl} weights. The temporal transformer predicts a residual offset, which is added to the per-frame parameters from the spatial encoder. This residual branch is initialised to zero, so training starts from the spatial encoder's predictions. The temporal transformer then learns corrective updates gradually, without destabilising these predictions. All training is conducted on 16 NVIDIA GH200 120GB GPUs across 4 nodes.

\noindent\textbf{Baseline Comparison.}
We compare our model against three established baselines: SMIRK~\cite{smirk}, Pixel3DMM~\cite{pixel3dmm} and EMICA. EMICA extends EMOCA~\cite{emoca} with components from related methods~\cite{deca, spectre, mica}. We also compare against architectural variants and training configurations of our own model, detailed in \Cref{subsec:ablation_studies}.

\subsection{Quantitative Evaluation}
\label{subsec:quantitative_evaluation}

We evaluate on the test splits of the three sign language datasets~\cite{phoenix-2014t,how2sign,csl-daily}. Since 3D ground-truth annotations are unavailable for these datasets, we evaluate performance using two primary metrics, temporal smoothness error and landmark error, with the results summarised in \Cref{tab:quantitative-metrics}.

\noindent\textbf{Temporal Smoothness Error. }
The temporal smoothness error measures how smoothly the predicted mesh changes between adjacent frames. It is computed as the mean Euclidean distance, in millimetres, between predicted mesh vertices in consecutive frames. Lower values indicate smoother motion with less frame-to-frame jitter. Our model achieves the lowest error on all three datasets, with an average reduction of $37.8\%$ over the best baseline method.

\noindent\textbf{Temporal Smoothness Error Under Occlusion. }
We also compute temporal smoothness error on a subset where the visibility score changes by more than $0.1$ between adjacent frames. This subset captures transitions into and out of severe occlusion. Our model again achieves the lowest error, reducing it by an average of $58.5\%$ over the best baseline. This indicates that our model maintains temporal smoothness even under severe occlusion, where the baselines degrade most (\Cref{fig:teaser}).

\noindent\textbf{Landmark Error.} 
Temporal smoothness alone does not fully capture reconstruction performance, as a static mesh prediction could achieve minimal temporal smoothness error without accurately modelling facial features. Landmark error therefore evaluates the geometric alignment between the projected 3D reconstruction and 2D landmarks detected at a uniform $224 \times 224$ resolution, where lower pixel values indicate better accuracy. Evaluations using two independent detectors, MediaPipe~\cite{mediapipe} and FAN~\cite{fan}, show strong agreement, confirming the reliability of our setup. Our method achieves landmark errors comparable to or lower than those of all baselines, showing that the gains in temporal smoothness and occlusion robustness do not come at the cost of reconstruction fidelity.

\noindent\textbf{Inference Time Comparison. }
\Cref{tab:inference_time} reports the inference speed of each method in frames per second. All methods use identical preprocessing and batch sizes. Despite the small overhead of computing visibility scores and running the temporal transformer, our model runs close to SMIRK~\cite{smirk}. In contrast, EMICA and Pixel3DMM are considerably slower. Throughput varies across datasets due to differences in input frame resolution.

\begin{table}[t]
  \caption{\textbf{Inference speed of each method across datasets.}
  Throughput is reported in frames per second (FPS).
  Higher is better, and the best result for each dataset is shown in \textbf{bold}.}
  \label{tab:inference_time}
  \centering
  \setlength{\tabcolsep}{6pt}
  \resizebox{\columnwidth}{!}{%
  \begin{tabular}{@{}lccc@{}}
    \toprule
     & \multicolumn{3}{c}{Throughput (FPS)$\uparrow$} \\
    \cmidrule(l){2-4}
    Method & How2Sign & CSL-Daily & PHOENIX-2014T \\
    \midrule
    SMIRK~\cite{smirk}     & \textbf{39.7} & \textbf{103.4} & \textbf{148.4} \\
    EMICA~\cite{emoca, deca, mica, spectre}     & 25.9 & 43.5 & 50.4 \\
    Pixel3DMM~\cite{pixel3dmm} & 0.65 & 0.51 & 0.37 \\
    \midrule
    Ours & 35.3 & 78.6 & 104.7 \\
    \bottomrule
  \end{tabular}%
  }
\end{table}



\subsection{Qualitative Evaluation}
From the visual results in \Cref{fig:occlusion_handling_sequences}, it is evident how well our model reconstructs faces under occlusion. In contrast, SMIRK~\cite{smirk}, on average the second-best method in terms of landmark error, exhibits the worst visual performance during occlusions. It frequently predicts extreme and distorted facial geometries, a limitation acknowledged by its authors. Furthermore, under heavy occlusion, all baseline methods occasionally lose track of the face orientation and shape. While Pixel3DMM~\cite{pixel3dmm} incorporates temporal information during optimisation, it fails to achieve the same robust performance as our method. Our approach demonstrates the smoothest transitions across these occluded frames, which is consistent with our quantitative findings.

\subsection{Ablation Studies and Analysis}
\label{subsec:ablation_studies}

\noindent\textbf{Effect of Visibility-Guided Temporal Modelling.}
To assess the contribution of the temporal modelling, we compare the full model against a spatial-only variant that omits the temporal transformer and reconstructs each frame independently. As shown in \Cref{tab:quantitative-metrics}, the temporal transformer has little effect on landmark accuracy but substantially improves temporal smoothness. Averaged across the three datasets, the full model reduces the temporal smoothness error by $30\%$ over all frames and $42\%$ on occluded frames. Most of this gain comes from the temporal transformer itself, as the variant without synthetic occlusions already achieves reductions of $29\%$ and $38\%$. Qualitatively (\Cref{fig:occlusion_handling_sequences}), the spatial-only variant predicts more natural, forward-facing faces under occlusion than SMIRK, and in several sequences than EMICA and Pixel3DMM. However, without access to surrounding frames, it defaults to a closed, neutral mouth whenever the face is occluded, so the mouth opens and closes abruptly as the hand passes. The full model instead draws on visible neighbouring frames through visibility-guided attention, inferring plausible expressions beneath the hand and producing smooth transitions throughout occluded sequences.

\begin{figure}[t]
  \centering
   \includegraphics[width=\linewidth]{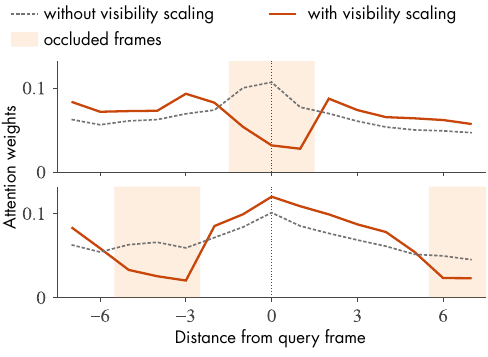}
  \caption{\textbf{Effect of visibility scaling on temporal attention weights.}
  Each plot shows how strongly the centre frame attends to each neighbouring frame, with and without visibility scaling. Shaded regions mark occluded frames.
  An occluded query frame (top) shifts its attention towards nearby visible frames.
  A visible query frame (bottom) keeps its peak, while occluded neighbours are suppressed.}
  
   \label{fig:attention-vis}
\end{figure}

\noindent\textbf{Visualisation of Visibility-Guided Attention.}
\Cref{fig:attention-vis} confirms that visibility scaling behaves as intended, with attention governed by frame reliability rather than temporal proximity alone.
Occluded frames are therefore reconstructed from clean temporal context, and clean frames are protected from occluded ones.
This explains why the temporal transformer brings its largest gains on occluded frames, where per-frame methods are least reliable.

\noindent\textbf{Effect of Synthetic Occlusion Supervision.}
To assess the benefit of using synthetic occlusions to augment the data, we compare the full model against a variant with the same architecture that is trained without them. Removing synthetic occlusions changes the quantitative metrics only slightly. However, the clearest differences appear qualitatively (\Cref{fig:occlusion_handling_sequences}). Under heavy occlusion, this variant behaves much like the spatial-only model and still tends towards a closed, neutral mouth, whereas the full model can predict an open mouth when required, as seen in several sequences. In this variant, the temporal transformer smooths the transitions into and out of occlusion, but cannot recover the expression beneath the hand. We attribute this to missing supervision, as the landmark loss is masked out over occluded regions. The architecture alone therefore does not lead the temporal transformer to infer occluded expressions. Synthetic occlusions provide the supervision that teaches it to use visible neighbouring frames as a reference for the expression beneath the hand.

\section{Conclusion}
\label{sec:conclusion}
We presented a 3D face reconstruction framework for sign language video annotation that stays robust under hand-over-face occlusions. A diffusion-based augmentation pipeline provides ground-truth supervision for occluded facial regions. A visibility-guided temporal transformer with windowed attention stops occluded frames from corrupting clean neighbours. Together, these components improve temporal smoothness and occlusion recovery over prior methods while keeping landmark accuracy competitive. We hope this work provides a solid annotation foundation for sign language generation, bringing realistic signing avatars a step closer for the Deaf and Hard-of-Hearing community.

\noindent\textbf{Limitations and Future Work.} Our method inherits a limitation of FLAME~\cite{flame}, which does not model the teeth or tongue. This matters for sign language, where tongue position and teeth visibility in an open mouth are non-manual features that can carry linguistic meaning. Future work could adopt a face model with an explicit mouth interior, allowing these cues to be captured in the annotations.

\section*{LLM Usage Statement}
Large language models (specifically, Claude and Gemini) were used to assist with writing the manuscript, including polishing the text and correcting grammar and spelling. No generative AI tools were used for research ideation, analysis or the generation of results. The authors take full responsibility for all content presented in this work.
\section*{Acknowledgements}
R. Zuo was supported by EPSRC Project GNOMON (EP/X011364/1) and Turing AI Fellowship (EP/Z534699/1). The authors acknowledge the use of resources provided by the Isambard-AI National AI Research Resource (AIRR). Isambard-AI~\cite{mcintosh2024isambard} is operated by the University of Bristol and is funded by the UK Government's Department for Business, Innovation, Science and Trade via UK Research and Innovation; and the Science and Technology Facilities Council [ST/AIRR/I-A-I/1023].


{
    \small
    \bibliographystyle{ieeenat_fullname}
    \bibliography{main}
}
\clearpage
\appendix
\setcounter{figure}{0}
\renewcommand{\thefigure}{S\arabic{figure}}

\twocolumn[{%
\renewcommand\twocolumn[1][]{#1}%
\maketitlesupplementary
\begin{center}
  \centering
  \includegraphics[width=\linewidth]{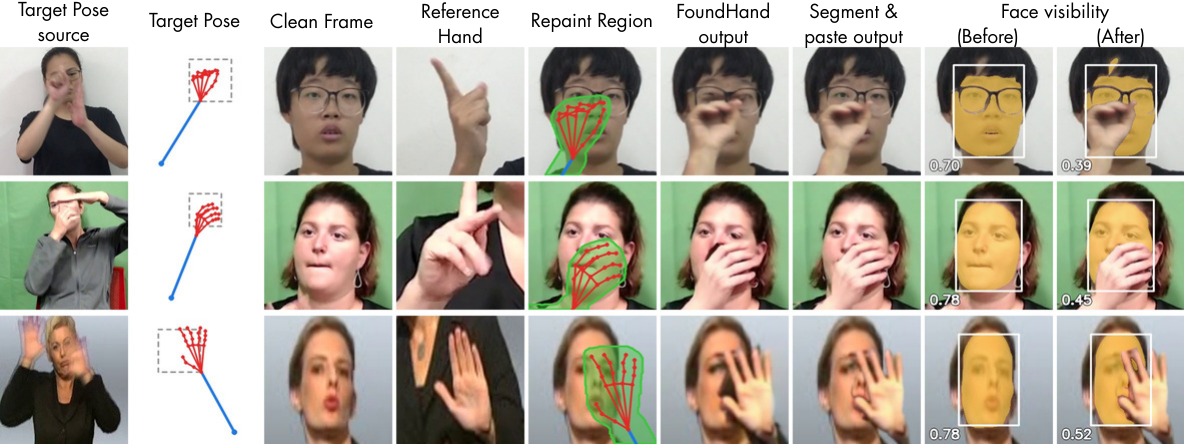}
  \captionof{figure}{\textbf{Step-by-step visual examples of the synthetic occlusion generation pipeline.} Each row shows the generation of one synthetic occlusion. From left to right, we show the source frame from which the target pose is taken, the target pose, the clean frame onto which the occlusion is generated and the reference hand. The repaint region shows the target pose placed on the clean frame. The FoundHand output contains the synthesised hand, but pixels around the hand also change. This includes darker regions, as seen in the second and third rows. The segment and paste step fixes this by pasting only the synthesised hand onto the clean frame. This gives a cleaner result in which every visible face pixel is unchanged from the clean frame. The last two columns show the visible face region before and after the occlusion. The region shrinks as the hand covers the face, and the visibility score (bottom left) drops accordingly.}
  \label{fig:suppl-visual-synthetic-occlusion-pipeline}
\end{center}
\vspace{1em}
}]

\section{Synthetic Occlusion Generation: Additional Visuals and Details}
\label{sec:supp-synthetic-occlusion}

This section adds further implementation details to Section~3.1 of the main paper. \Cref{fig:suppl-visual-synthetic-occlusion-pipeline} shows each intermediate output of the full pipeline on samples from all three datasets. It also shows why the segment and paste step is needed. The raw FoundHand output alters pixels around the hand, whereas the pasted result keeps every visible face pixel unchanged and gives a clean composite.

We apply filtering both before and after generation. Before generation, we keep only clean frames where nearly all face keypoints are detected and both hands are clear of the face. We also reject frames whose visible-face ratio drops sharply relative to an adjacent frame, which catches occlusions the pose estimator misses. Reference hands must be detected confidently and must not overlap the face or the other hand. After generation, each composite must pass this check: the visible-face ratio must drop by at least $0.1$, which rejects hands that land beside the face rather than over it. Of all generation attempts, $63.8\%$ pass this check, and the kept samples reduce the visible-face ratio by $0.17$ to $0.21$ on average, depending on the dataset. Overall, $73.8\%$ of training windows end up with at least one synthetic occlusion.

\begin{figure*}[htbp!]
  \centering
   \includegraphics[width=\linewidth]{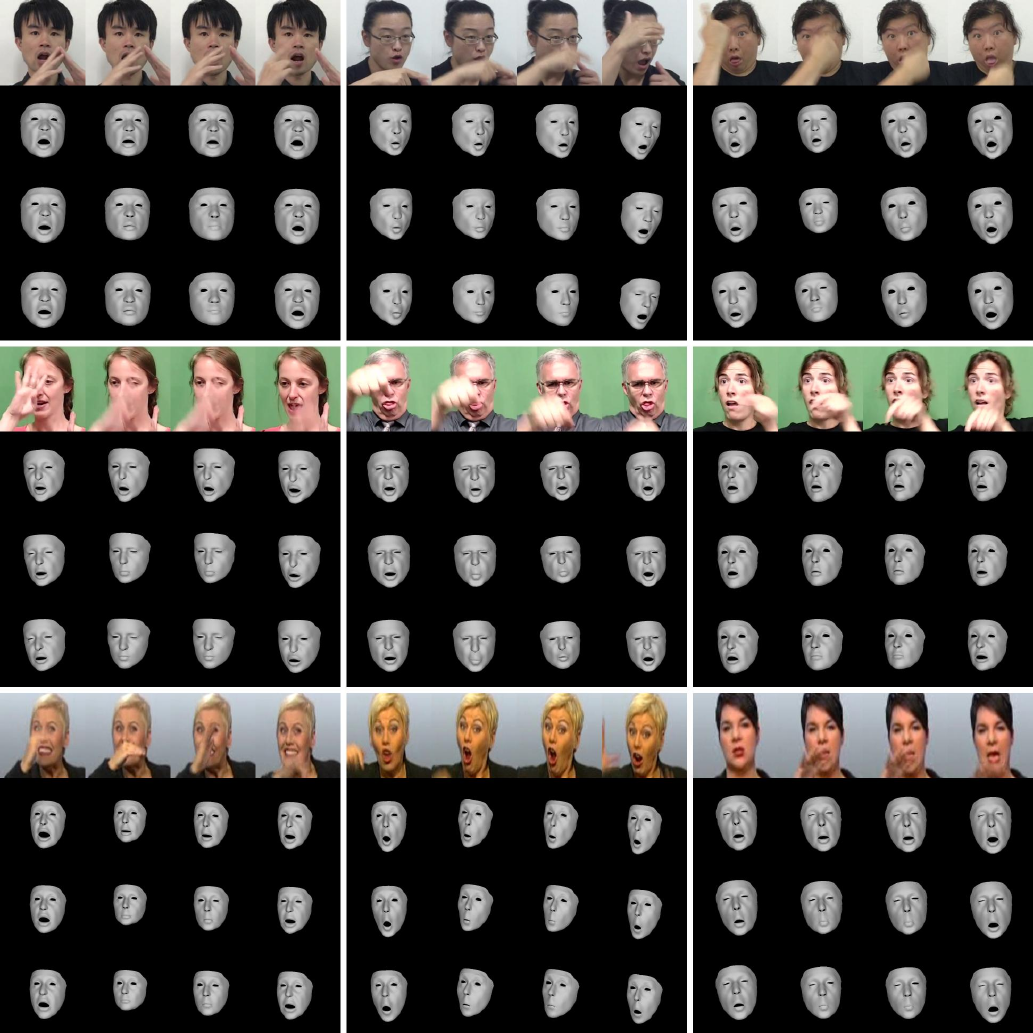}

   \caption{\textbf{Comparison of our full method against ablations under mouth occlusion.} Each block shows four consecutive frames from a sign language sequence, drawn from the three datasets used in the paper. Within each block, the rows show the input frames and the outputs of Ours, Ours (w/o synthetic occlusions) and Ours (spatial only). In each sequence a hand covers the mouth in the middle two frames. Both ablations collapse to a closed, neutral mouth as soon as the occlusion begins, producing an abrupt jump in expression. Ours instead carries the open mouth shape through the occluded frames, consistent with the frames before and after. This shows that both synthetic occlusion training and temporal context are needed to reconstruct the mouth plausibly when it is hidden.}
   \label{fig:suppl-occlusion-handling-sequences}
\end{figure*}
\section{Additional Qualitative Results Under Hand Occlusion}

We provide two supplementary videos that compare reconstructions over full signing sequences. \texttt{supp\_video1\_baselines.mp4} compares our method with SMIRK, EMICA and Pixel3DMM. The improvement in temporal smoothness is clearly visible. The baselines jitter between frames, particularly when the hand passes over the face, whereas our reconstructions remain stable throughout.

\texttt{supp\_video2\_ablations.mp4} compares the full model with the two variants from Section~4.3 of the main paper. The gain in smoothness over the spatial-only variant is again clear, since this variant reconstructs each frame independently. The difference between the temporal models trained with and without synthetic occlusions is more subtle. Both produce smooth transitions, so the effect of synthetic occlusions is best seen by examining individual sequences under heavy occlusion. In several sequences, the variant without synthetic occlusions tends towards a closed, neutral mouth beneath the hand. In contrast, the full model predicts an open mouth when the surrounding frames indicate one. \Cref{fig:suppl-occlusion-handling-sequences} shows further examples of this difference.

\end{document}